\documentclass[11pt,letterpaper]{iffyuan}

\usepackage[all]{hypcap}
\usepackage{algorithm}
\usepackage{algorithmicx}
\usepackage{algpseudocode}
\usepackage{subcaption}
\expandafter\def\csname ver@subfig.sty\endcsname{}
\usepackage{subfig}
\usepackage{float}
\usepackage{bigstrut}
\usepackage{mathtools}
\usepackage{amsthm}
\usepackage{mathrsfs}
\usepackage{nicefrac}
\usepackage{wrapfig}
\usepackage{enumitem}
\usepackage{adjustbox}
\usepackage{rotating}
\usepackage{makecell}
\usepackage{xspace}
\usepackage{tikz}
\usepackage{array}
\tcbuselibrary{skins}

\newcommand*\circled[1]{\tikz[baseline=(char.base)]{\node[shape=circle,fill=black,text=white,draw,inner sep=.1pt] (char) {#1};}}

\newcommand{\yyf}[1]{#1}
\newcommand{\hyt}[1]{#1}
\newcommand{\red}[1]{#1}

\newcommand{\method}{OnCue}

\definecolor{lightblue}{rgb}{0.22,0.45,0.70}%
\definecolor{Gray}{gray}{0.95}
\definecolor{Cornsilk}{rgb}{1.0, 0.97, 0.86}
\definecolor{oursblue}{HTML}{DCE9F7}

\crefname{equation}{Eq.}{Eqs.}
\crefname{algorithm}{Alg.}{Algs.}
\crefname{section}{Sec.}{Secs.}
\crefname{figure}{Fig.}{Figs.}
\crefname{table}{Tab.}{Tabs.}
\crefname{appendix}{App.}{Apps.}

\title{Remember What Matters: On-Demand Memory for Long-Horizon Robotic Manipulation}
\runningtitle{Remember What Matters: On-Demand Memory for Long-Horizon Robotic Manipulation}

\author[1]{Yaoting Huang}
\author[1,\dag]{Yifu Yuan}
\author[1]{Yue Wang}
\author[1]{Yutong Li}
\author[1]{Shuoheng Zhang}
\author[1]{Hongyao Tang}
\author[1]{Pengyi Li}
\author[1]{Yi Ma}
\author[1]{Yan Zheng}
\author[1,\dag]{Jiangye Hao}

\affiliation[1]{Tianjin University}
\contribution{
\dag\hspace{.1em}Corresponding authors: Yifu Yuan (\href{mailto:yuanyf@tju.edu.cn}{yuanyf@tju.edu.cn}), Jianye Hao (\href{mailto:jianye.hao@tju.edu.cn}{jianye.hao@tju.edu.cn})}

\abstract{%
Memory is essential for long-horizon robotic manipulation: robots must remember task progress and retrieve historical visual details. The key lies in accurately associating the current task with relevant memory. We propose \method{}, a hierarchical memory framework that supports task-guided recall. Language descriptions record task progress, while subtask indices address the corresponding historical visual memories; scene-level and object-level memory preserve scene layout, object appearance, and location. The high-level planner generates the current subtask, selects relevant completed stages for visual-memory retrieval, and predicts bounding boxes around task-relevant objects in the current observation for future memory storage; the low-level executor combines the current image, subtask, and retrieved visual memory to execute manipulation. We evaluate \method{} on RMBench and RoboTwin-MeM, achieving average success rates of 84.0\% and 95.8\%, respectively, outperforming the strongest baseline by 16.2 and 19.8 percentage points. We also evaluate on three tasks across two real robot platforms, achieving an average success rate of 88.3\%. We further conduct ablation studies and demonstrate the importance of memory design for long-horizon robotic manipulation.
}

\metadata[Keywords]{Robotic Manipulation, Long-Horizon Manipulation, Embodied Memory, Vision-Language-Action Models}
\newcommand{\codeurl}{https://github.com/quark404/OnCue}
\newcommand{\Modelurl}{https://huggingface.co/QwQ2/OnCue}
\metadata[\faGithub\ Code]{\href{\codeurl}{\codeurl}}
\metadata[\faDatabase\ Model]{\href{\Modelurl}{\Modelurl}}
\metadata[\faEnvelope\ Contact]{\href{mailto:quark404@tju.edu.cn}{quark404@tju.edu.cn}}

\setteamlogo{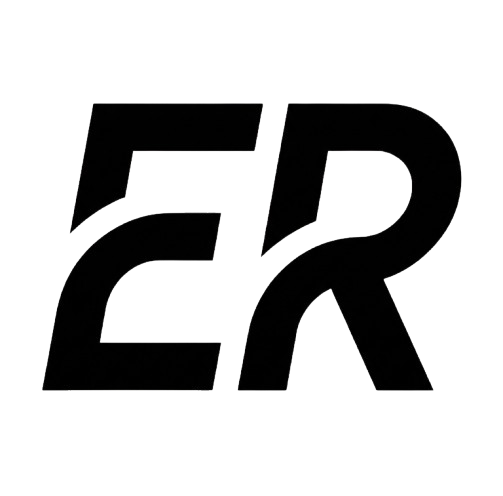}

\begin{document}

\maketitle

\section{Introduction}


\red{Recent Vision-Language-Action (VLA) policies perform well in robotic manipulation, but they still struggle with memory-dependent tasks~\citep{brohan2022rt, brohan2023rt}. Manipulation is partially observable: objects may be occluded or out of view, and task progress cannot be inferred from current perception alone~\citep{huang2024out,mark2026bpp}. Therefore, robots need memory to integrate perception with history, tracking completed steps and retaining observed object and spatial layouts.}

To address this need, embodied memory-augmented methods provide historical context for current decisions by storing keyframes. These methods mainly explore two directions: \circled{1} \textbf{Stage-reasoning memory} extracts task stages from historical observations, providing compact progress information but potentially discarding visual details such as object appearance and scene layout~\citep{chen2026rmbench,sridhar2026scaling}. \circled{2} \textbf{Visual-recall memory} directly retains and encodes historical keyframes, preserving richer visual memory but also exposing the policy to scene content and intermediate states from different execution stages~\citep{yang2026eventvla,li2025cronusvla}. These two forms of memory therefore address complementary needs: the robot must both understand what happened in the past and identify which evidence from that history is relevant to the current decision. This leads to a key question: \textbf{How can we locate the relevant historical stage from the current task context and then retrieve the visual memory within that stage for action generation?} Existing approaches provide either task-level semantics or historical visual content, but do not explicitly establish this path from current task semantics to the relevant historical stage and then to the evidence required for action.

To address this gap, we propose \method{}, a hierarchical memory framework that retrieves visual evidence \textbf{on cue}. \method{} organizes memory construction, retrieval, and update into a closed loop throughout interaction. The high-level Planner generates the next subtask from the current observation and the progress record of completed subtasks \textbf{(language memory)}, while also identifying which historical stages should be recalled and which task-relevant objects should be preserved. For the selected stages, the system retrieves the corresponding scene-level and object-level visual evidence \textbf{(visual memory)} from the Memory Bank and provides it to the low-level Executor. The low-level Executor combines the current observation with the subtask description and, when visual memory is retrieved, incorporates the corresponding visual memory through cross-attention to generate continuous actions. A subtask completion classifier monitors execution and triggers memory updates, completing the embodied memory loop.

We evaluate \method{} on two memory-related manipulation benchmarks, RMBench and RoboTwin-MeM. \method{} achieves average success rates of 84.0\% and 95.8\%, respectively, outperforming the strongest baseline by 16.2 and 19.8 percentage points. Representative tasks further reveal the complementary roles of language memory and visual memory: on the Press Button task, which primarily requires stage and counting information, \method{} improves the success rate from 3\% to 87\%; on the Observe and Pick Up task, which requires recalling the identity of an occluded object, the success rate improves from 21\% to 74\%. Removing visual memory causes the success rate on the latter task to drop to 3\%, indicating that language memory alone are insufficient to replace visual memory. We further achieve an average success rate of 88.3\% on three difficult multi-stage tasks across two real robotic arm platforms, demonstrating the effectiveness of \method{} in physical-world manipulation. The main contributions of this paper are as follows:

\begin{itemize}[leftmargin=*,nosep]

\item We characterize historical dependencies as a \textbf{cross-temporal evidence routing} problem, where completed subtasks provide historical addresses, visual memory serves as evidence payloads, and relevant memory are retrieved according to the current task. 

\item We design a \textbf{hierarchical memory architecture} in which the high-level Planner performs subtask planning, historical retrieval, and future information selection, while the low-level Executor combines the current observation and subtask description with retrieved visual memory to generate actions. A completion classifier closes the loop by triggering memory updates.

\item We validate \method{} on two simulation benchmarks and two real robot platforms, achieving success rates of 84.0\% and 95.8\% on RMBench and RoboTwin-MeM, respectively, and comprehensively analyze the core design choices of \method{} through ablations.

\end{itemize}

\begin{figure}[t]
    \centering
    \includegraphics[width=\linewidth]{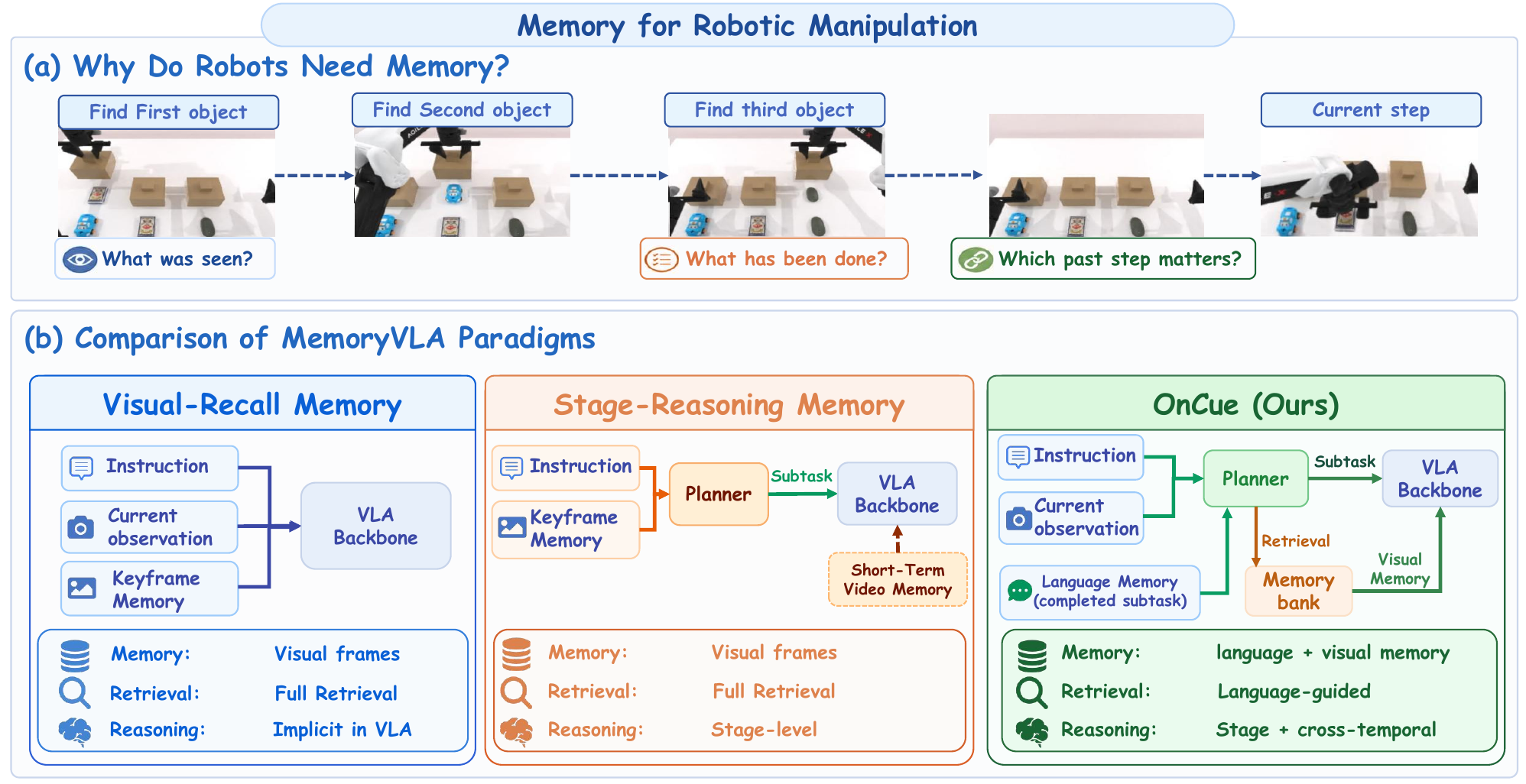} 
    \vspace{-10pt}
    \caption{\red{\textbf{Memory-based manipulation requires:} visual recall, task-progress reasoning, and cross-temporal association. \method{} connects task progress with relevant historical visual evidence.}}
    \label{fig:insight}
\end{figure}

\section{Related Work}
\subsection{History-Dependent Robotic Manipulation}

Long-horizon manipulation tasks require agents to execute sequential actions over extended time spans, where decisions at each step also depend on prior events \citep{community2026starvla,zheng2026x,o2024open,huang2022language}. Existing research addresses this challenge from two main perspectives. High-level planning methods leverage vision-language model (VLM) to decompose instructions into ordered subtask sequences, which are then executed by low-level policies \citep{huang2026robopin,yuan2026seeing,wei2025cyclemanip}. These methods excel at task decomposition and stage reasoning, but planning itself typically does not maintain an explicit history of execution states; they perform well on conventional long-horizon tasks, yet their performance degrades substantially on tasks that require memorizing key information or tracking states across stages. Closed-loop feedback methods continuously detect task progress or key state changes during execution and adjust subsequent actions accordingly \citep{yuan2026embodied,ahn2022can,yuan2026embodied1,intelligence2025pi}. While these methods mitigate the sensitivity of open-loop planning to execution errors, their state judgments still rely mainly on current observations—closed-loop feedback fails when critical states have already disappeared from history. A common limitation of the above methods is that they assume task-relevant information is always available in the current observations, and they fail to address the core non-Markovian decision problem of how to recover key information.

\subsection{Memory Mechanisms in Embodied AI}

Memory mechanisms in embodied AI have received extensive attention in recent years. Based on their functionality, existing work falls into two broad categories. Stage-reasoning memory: these methods infer the current subtask from multiple historical keyframes, with representative work including MemER and Mem-0 \citep{sridhar2026scaling,chen2026rmbench}. Their advantage lies in extracting task progress information from visual history via semantic compression, thereby effectively supporting stage-level reasoning; however, this compression process inevitably discards fine-grained visual attributes—such as object appearance and spatial affordances—leading to degraded performance in scenarios requiring precise visual judgments. Visual-recall memory: these methods directly store historical keyframes or visual features to enable historical visual recall. For example, EventVLA directly encodes keyframes to preserve visual content \citep{yang2026eventvla}, while MemoryVLA and CronusVLA extend the policy's temporal horizon via visual caches or external memory banks \citep{shi2026memoryvla,li2025cronusvla}. These methods have a natural advantage in visual fidelity, but keyframes themselves do not encode task progress or stage semantics; the planner must repeatedly infer the current stage from pixels, making it difficult to determine the specific operation required in multi-stage long-horizon tasks.


\red{Concurrent works further explore memory-augmented robotic manipulation. MemoryWAM~\citep{yang2026memorywam} combines recent frames, anchor frames, and compressed gist tokens to efficiently preserve long-term historical information, while BridgeVLA++~\citep{li2026bridgevla++} integrates temporal and spatial memory to capture interaction history and spatial context. While these approaches emphasize effective historical representation and utilization, \method{} focuses on identifying and retrieving task-relevant evidence according to the current task progress. Specifically, it integrates structured task-progress tracking, selective visual evidence retrieval, and completion-driven memory updates, bridging stage reasoning and historical visual recall.}

\section{Method}
\label{sec:method}

\begin{figure}[t]
    \centering
    \includegraphics[width=\linewidth]{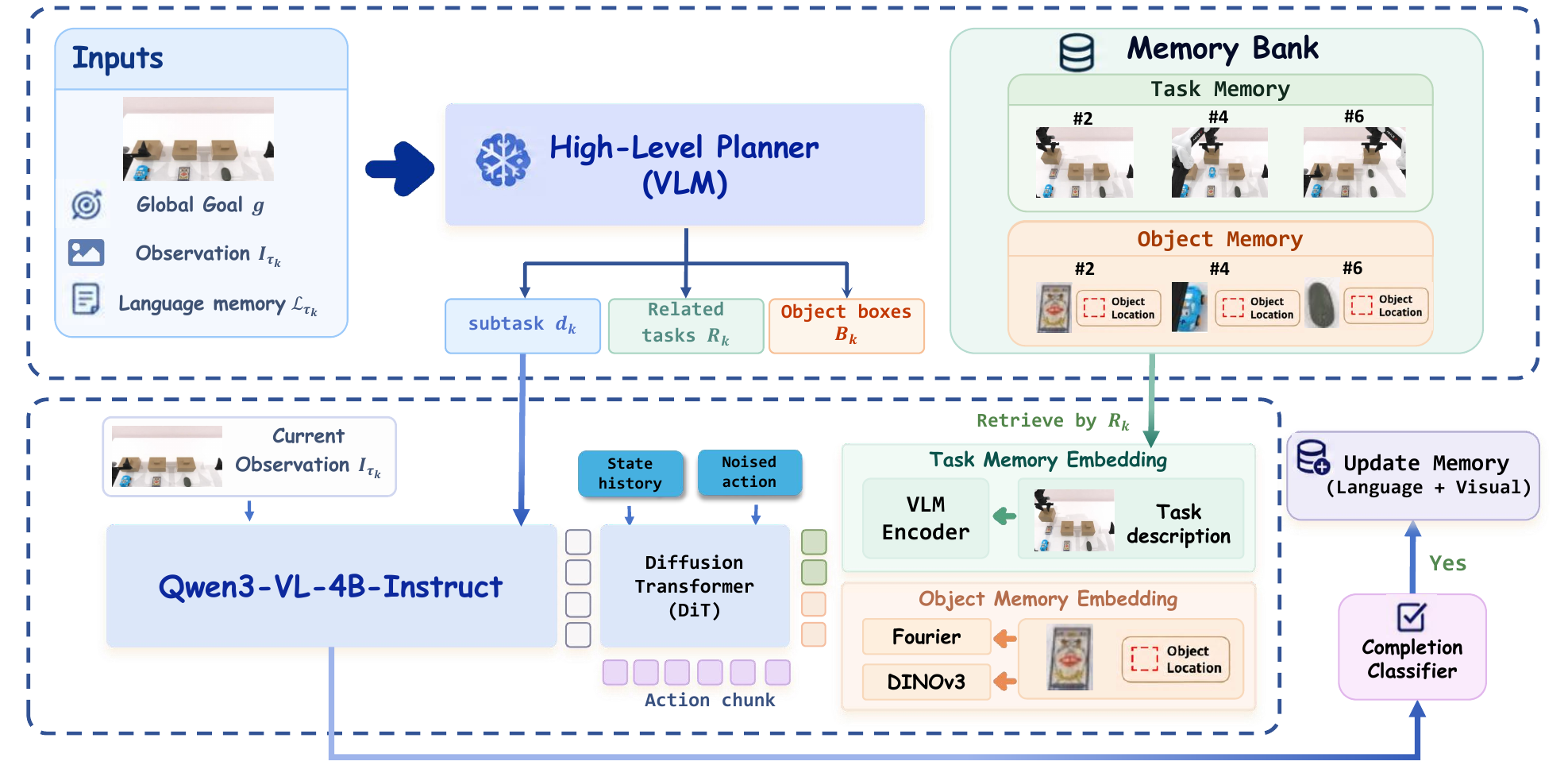} 
    \vspace{-10pt}
    \caption{\red{\textbf{Overview of \method{}.} \method{} retrieves visual memory via the Planner, then injects it into the VLA. After the classifier determines that the subtask is finished, it updates the language memory and visual memory.}}
    \label{fig:overview}
\end{figure}

\yyf{\method{} is a hierarchical memory architecture comprising three collaborating modules: a high-level VLM-based \textbf{Planner}~\citep{bai2025qwen3}, a low-level VLA-based \textbf{Executor}~\citep{intelligence2025pi_}, and a \textbf{Completion Classifier} that monitors task progress, as shown in Figure~\ref{fig:overview}. The modules form a closed-loop \textbf{Plan--Retrieve--Execute--Update} process. At each boundary, the Planner reasons over the current observation and the language memory to determine the next subtask, identify relevant objects whose visual evidence should be preserved, and selectively retrieve visual memory from memory bank. The low-level Executor then combines the current observation with the retrieved visual memory to execute the current subtask, while the completion classifier determines whether the subtask is completed and triggers the corresponding memory update. Section~\ref{method:high_level} presents the high-level Planner and its memory construction and retrieval; Section~\ref{method:low_level} describes memory-conditioned action generation in the low-level Executor; and Section~\ref{method:classifier_loop} covers subtask completion classifier and the full closed-loop execution pipeline. The related pseudocode is provided in Appendix~\ref{app:exec}.}

\subsection{Language-Guided Memory Construction and Cross-Temporal Retrieval}
\label{method:high_level}


\yyf{We adopt the vision-language model Qwen3-VL-8B-Instruct~\citep{bai2025qwen3} as the high-level Planner and maintain a structured, task-indexed \textbf{Memory Bank} storing visual memory. The Planner is further adapted with task-specific LoRA fine-tuning to jointly reason over task progress, identify task-relevant objects, and retrieve visual memory when needed~\citep{hu2021lora}. In this section, we introduce \circled{1} how language memory uses subtask indices as historical addresses for task progress, \circled{2} how visual memory of dual granularity, i.e., scene-level and object-level evidence, is acquired and stored, and \circled{3} how memory routing and encoding are performed during interaction.}


\yyf{\textbf{Language Memory: Task Progress as Historical Addresses.}
Rather than maintaining complete interaction history, \method{} represents historical progress as language memory $\mathcal{L}_t$: an ordered record of completed subtasks, where each entry pairs subtask index $i$ with language description $d_i$,
\begin{equation}
\mathcal{L}_t = \{(i, d_i)\}_{i=1}^{N_t},
\end{equation}
where $N_t$ is the number of completed subtasks up to time $t$. This indexed representation records what has been completed in a compact form, and the subtask index $i$ serves as the historical address under which the visual memory of the corresponding subtask is stored. We provide $\mathcal{L}_t$ to the Planner as prompt, allowing it to reason about task progress and to generate a retrieval cue: the current subtask, the historical addresses to be recalled, and the task-relevant objects whose evidence should be retained. More details are provided in Appendix~\ref{app:planner_prompt}.}


\yyf{\textbf{Visual Memory: Task-Indexed Scene and Object Evidence.}
The historical addresses of language memory are coupled with a structured Memory Bank that stores visual memory, so that each completed subtask $i$ is associated with a task-indexed visual memory,
\begin{equation}
\mathcal{M}_i = \left(M_i^{\mathrm{scene}}, M_i^{\mathrm{obj}}\right).
\end{equation}
Visual memory is therefore of dual granularity, consisting of scene-level and object-level evidence: \circled{1} \textbf{Scene-level memory} retains the starting frame $I_i^{\mathrm{start}}$ of each subtask, preserving the scene configuration that may become relevant to later subtasks. \circled{2} \textbf{Object-level memory} stores task-relevant objects as pairs of bounding boxes and cropped images, which capture their spatial configuration and visual appearance, respectively. For each subtask, multiple object memory can be stored. The Planner predicts the task-relevant object regions, which are refined with SAM3~\citep{carion2026sam} and used to obtain the new bounding boxes and the corresponding crops.}

\yyf{\textbf{Active Cross-Temporal Retrieval.}
At each subtask boundary $\tau_k$, the Planner receives the current observation $I_{\tau_k}$, the global goal $g$, and the language memory $\mathcal{L}_{\tau_k}$, and predicts:
\begin{equation}
(d_k,\mathcal{R}_k,\mathcal{B}_k)=
P(I_{\tau_k},g,\mathcal{L}_{\tau_k}),
\end{equation}
where $d_k$ denotes the subtask description, $\mathcal{R}_k$ denotes the set of historical addresses for visual memory retrieval, and $\mathcal{B}_k$ denotes the task-relevant object regions. Importantly, retrieval is restricted to completed subtasks, $\mathcal{R}_k \subseteq \{1,\ldots,k-1\}.$ This constraint keeps every retrieved address strictly in the past, so that the Planner can only recall evidence that has already been observed. The key principle: visual memory is retrieved on cue. When current observation and language memory are sufficient for the subtask, the Planner sets $\mathcal{R}_k=\varnothing$, and no historical visual memory is introduced into the low-level Executor. When language-level task progress cannot resolve a historical dependency, the Planner explicitly identifies the relevant historical addresses and retrieves their visual memory.}


\yyf{\textbf{Visual Memory Encoding.}
Given the retrieved historical addresses $\mathcal{R}_k$, corresponding visual memory is encoded into representations for the low-level Executor. \circled{1} \textbf{Scene-level memory encoding:} we jointly encode the starting frame $I_i^{\mathrm{start}}$ and the related description $d_i$ using a VLM-encoder~\citep{bai2025qwen3}, obtaining task-conditioned representation $x_i^{\mathrm{task}}$. \circled{2} \textbf{Object-level memory encoding:} the cropped image $y_{ij}$ is encoded with DINOv3~\citep{simeoni2025dinov3} to obtain appearance features $v_{ij}$, while the corresponding bounding box is encoded using Fourier features to obtain spatial features $s_{ij}$~\citep{tancik2020fourier}. These features are fused by a lightweight multimodal module to form the representation of each object. The object representations of the same subtask are concatenated to form $z_i^{\mathrm{mem}}$. Retrieved representations are aggregated and passed to the low-level Executor.}


\subsection{Memory-Conditioned Action Execution}
\label{method:low_level}

In this section, we introduce how the low-level Executor incorporates the visual memory retrieved by the Planner into action generation. 

\textbf{Memory-Conditioned Action Generation.}
The low-level Executor uses a VLM-conditioned Diffusion Transformer (DiT) policy~\citep{peebles2023scalable}. The VLM encodes the current image and subtask instruction into image and text token embeddings, which are projected into the DiT feature space through an MLP to form the current condition $C_t$. The DiT query sequence consists of historical state tokens and noisy action tokens. At each DiT block, the query sequence first attends to the current condition:
\begin{equation}
h' = h + \operatorname{Attn}_{\text{cur}}\left(\operatorname{Norm}(h), C_t, C_t\right).
\end{equation}
Here, $t$ denotes the decision step, $h$ denotes the hidden states of the query sequence. $\operatorname{Norm}(\cdot)$ denotes layer normalization, and $\operatorname{Attn}_{\text{cur}}(\cdot,\cdot,\cdot)$ denotes cross-attention.
When the retrieved historical memory $\mathcal{R}_k$ is non-empty, the visual memory are obtained from the Memory Bank and encoded as the historical memory representation $z_k^{\text{mem}}$. These representations are incorporated through an additional memory cross-attention branch:
\begin{equation}
h^{\text{mem}} = h' + A_{\text{mem}}\left(\operatorname{Attn}_{\text{mem}}\left(\operatorname{Norm}_{\text{mem}}(h'), z_k^{\text{mem}}, z_k^{\text{mem}}\right)\right),
\end{equation}
where $A_{\text{mem}}$ is a learnable residual adapter that modulates the memory-conditioned residual. When no historical visual memory is retrieved, i.e., $\mathcal{R}_k=\varnothing$, the memory branch is skipped and $h^{\text{mem}}=h'$. Therefore, the current observation remains the primary grounding signal, while historical visual memory provides an additional source of information only when the Planner identifies a cross-temporal dependency. 

\subsection{Subtask Completion Classifier and Closed-Loop Execution}
\label{method:classifier_loop}

\yyf{In this section, we introduce subtask completion Classifier and the resulting memory updates.}

\textbf{Subtask Completion Classifier.}
During execution, \method{} continuously monitors the progress of the current subtask to determine when the system should transition to the next planning stage. We employ a Completion Classifier that aggregates temporally adjacent image and text tokens together with the corresponding robot state encodings, and fuses these multimodal features using a temporal Transformer to predict the probability that the current subtask has been completed:
\begin{equation}
p_t^{\text{end}} = C_\phi(I_{b:t}, d_k, \xi_{b:t}),
\end{equation}
where $b:t$ denotes the temporal segment from the monitoring start step to the current step, $d_k$ denotes the current subtask, and $\xi_{b:t}$ represents the corresponding robot state sequence. To reduce premature subtask transitions caused by transient predictions, we trigger a transition only when the completion probability exceeds a predefined threshold for two consecutive time steps.


\textbf{Memory Update.}
Once the completion criterion is satisfied, the current subtask is recorded in the language memory by appending its natural-language description $d_k$:
\begin{equation}
\mathcal{L}_{\tau_{k+1}}=
\mathcal{L}_{\tau_k}
\cup
{(k,d_k)},
\end{equation}
while the corresponding visual memory is written into the Memory Bank. The system then enters the next planning cycle, where the updated language memory provides the Planner with the latest task-progress information and the newly committed visual memory becomes available for future retrieval. In this way, each completed subtask simultaneously advances the task-progress representation and enriches the visual memory available to subsequent subtasks, completing the \textbf{plan--retrieve--execute--update} cycle. Finally, the relevant training parameter settings are provided in Appendix~\ref{app:training}.


\section{Experiments}
\label{sec:experiments}

\begin{table*}[t]
\centering
\caption{RMBench benchmark results. Each task is evaluated over 100 trials. Best result per subtask is bolded.}
\label{tab:rmbench}
\resizebox{\textwidth}{!}{%
\begin{tabular}{lccccccccc|c}
\toprule
Method & \shortstack{Observe and\\Pick Up} & \shortstack{Rearrange\\Blocks} & \shortstack{Put Back\\Block} & \shortstack{Swap\\Blocks} & \shortstack{Swap\\T} & \shortstack{Battery\\Try} & \shortstack{Blocks\\Ranking} & \shortstack{Cover\\Blocks} & \shortstack{Press\\Button} & \shortstack{Total\\Avg.} \\
\midrule
\rowcolor{gray!10} \multicolumn{11}{l}{\textit{Conventional VLA policies}} \\
DP                 & 1 & 0 & 0 & 11 & 20 & 10 & 10 & 0 & 0 & 5.8 \\
ACT                & 1 & 29 & 0 & 2 & 2 & 19 & 0 & 0 & 0 & 5.9 \\
$\pi_{0.5}$       & 9 & 13 & 11 & 24 & 15 & 16 & 6 & 0 & 0 & 10.4 \\
X-VLA              & 9 & 13 & 18 & 16 & 3 & 26 & 1 & 2 & 0 & 9.8 \\
QwenOFT            & 0 & 0 & 0 & 0 & 0 & 14 & 37 & 0 & 0 & 5.6 \\
\midrule
\rowcolor{gray!10} \multicolumn{11}{l}{\textit{Memory-augmented baselines}} \\
MemER              & 7 & 17 & 0 & 14 & 7 & 27 & 0 & 6 & 0 & 8.7 \\
Mem-0              & 4 & 89 & 90 & 67 & 14 & 28 & 18 & 68 & 0 & 42.0 \\
MemoryVLA (OpenVLA)& 0 & 22 & 50 & 17 & 9 & 25 & 12 & 40 & 0 & 19.4 \\
MemoryVLA (QwenOFT)& 2 & 53 & 81 & 76 & 9 & 33 & 53 & 69 & 0 & 41.7 \\
EventVLA           & 21 & \textbf{96} & 95 & 96 & \textbf{87} & \textbf{35} & 81 & \textbf{97} & 3 & 67.8 \\
\midrule
\rowcolor{blue!10} \textbf{\method{}} & \textbf{74} & 93 & \textbf{100} & \textbf{99} & 83 & 25 & \textbf{99} & 96 & \textbf{87} & \textbf{84.0} \\

\bottomrule
\end{tabular}%
}
\end{table*}

\hyt{We evaluate \method{} from four aspects: (1) comparing its performance against VLA and memory-augmented baselines on RMBench and RoboTwin-MeM; (2) conducting real-world experiments on the xArm and PiperX platforms to assess practical executability beyond simulation; (3) performing ablation studies and additional analyses to investigate the contributions of key components; and (4) analyzing failure cases to identify the major performance bottlenecks.}


\subsection{Simulation Results}
\label{simulation}

\textbf{Setup in Simulation Benchmark:}
To thoroughly assess the model's capability in long-horizon spatial reasoning, we conduct experiments on two simulation benchmarks: RMBench and RoboTwin-MeM. Tasks in RMBench are primarily conditioned on task progress, object identities, and spatial context. In contrast, RoboTwin-MeM features significantly longer average execution horizons and places greater emphasis on information acquired via environment interaction. \red{Following the benchmark evaluation protocols, we evaluate each task across 100 distinct seeds and report the corresponding task success rates. Further details are provided in Appendix~\ref{app:sim_tasks} and Appendix~\ref{app:evaluation_protocol}.}

We compare our method against a set of baselines, including conventional VLA policies (DP~\citep{chi2025diffusion}, ACT~\citep{zhao2023learning}, $\pi_{0.5}$~\citep{intelligence2025pi_}, X-VLA~\citep{zheng2026x}, and QwenOFT~\citep{community2026starvla}), as well as memory-augmented and event-driven approaches, such as MemER~\citep{sridhar2026scaling}, \red{Mem-0 (introduced alongside RMBench)~\citep{chen2026rmbench}}, MemoryVLA with two backbones~\citep{shi2026memoryvla}, and EventVLA~\citep{yang2026eventvla}.

\textbf{Evaluation on RMBench:} We evaluate \method{} on RMBench~\citep{chen2026rmbench}, with results summarized in Table~\ref{tab:rmbench}. \method{} achieves the highest average success rate of 84.0\% among all compared methods, demonstrating its powerful memory capabilities in long-horizon manipulation tasks. The benefits are particularly evident in two challenging subtasks. On \textit{Press Button}, our method raises the success rate from 3\%  to 87\%, as the task demands continuous tracking of completed counts, a capability directly enabled by task-progress memory. Similarly, on \textit{Observe and Pick Up}, the success rate improves from 21\% to 74\%, where retaining the visual identity of an occluded reference object is critical, aligning with the object-centric historical memory in \method{}. Meanwhile, \method{} attains a relatively lower success rate on \textit{Battery Try}, below the strongest baseline. We note that this subtask is the least saturated one among all compared methods: memory-augmented and memory-free baselines do not separate, indicating that the bottleneck of this subtask is not memory. This is mainly because the primary challenge of this task lies in correctly grasping the battery, which is difficult to learn from only the provided 50 demonstration trajectories.

 
\begin{table*}[t]
\centering
\caption{RoboTwin-MeM benchmark results. Each task is evaluated over 100 trials. Best result per subtask is bolded.}
\label{tab:robotwin}
\resizebox{\textwidth}{!}{%
\begin{tabular}{lcccccc|c}
\toprule
Method & \shortstack{Rearrange\\Blocks Hard} & \shortstack{Put Back\\Block Hard} & \shortstack{Pick Objects\\in Order} & \shortstack{Pick the\\Unhidden Block} & \shortstack{Cover\\Blocks Hard} & \shortstack{Find Seal and\\Seal Stamp} & \shortstack{Total\\Avg.} \\
\midrule
\rowcolor{gray!10} \multicolumn{8}{l}{\textit{Conventional VLA policies}} \\
$\pi_{0.5}$        & 20 & 19 & 1 & 14 & 0 & 8 & 10.3 \\
QwenOFT             & 3 & 26 & 0 & 0 & 0 & 0 & 4.8 \\
\midrule
\rowcolor{gray!10} \multicolumn{8}{l}{\textit{Memory-augmented baselines}} \\
MemER               & 32 & 4 & 12 & 2 & 0 & 26 & 12.7 \\
Mem-0               & 0 & 0 & 0 & 0 & 0 & 0 & 0.0 \\
MemoryVLA (OpenVLA) & 12 & 0 & 0 & 1 & 0 & 10 & 3.8 \\
MemoryVLA (QwenOFT) & 39 & 0 & 1 & 9 & 1 & 11 & 10.2 \\
EventVLA            & 62 & 93 & 90 & 54 & 94 & 63 & 76.0 \\
\midrule
\rowcolor{blue!10} \textbf{\method{}} & \textbf{98} & \textbf{100} & \textbf{96} & \textbf{100} & \textbf{100} & \textbf{81} & \textbf{95.8} \\

\bottomrule
\end{tabular}%
}
\end{table*}

\textbf{Evaluation on RoboTwin-MeM:} We further evaluate \method{} on the RoboTwin-MeM benchmark~\citep{yang2026eventvla}, which features occlusions and multi-stage procedures. Results in Table~\ref{tab:robotwin} show that \method{} attains an average complete-task success rate of 95.8\%, substantially outperforming all baselines. The largest improvement over EventVLA occurs on \textit{Pick the Unhidden Block}, soaring from 54\% to 100\%. This task requires the model to correctly identify the target after occlusion while simultaneously maintaining the correct execution stage—a scenario that jointly stresses both visual memory and task-progress tracking. The \method{}'s success rate demonstrates that its unified historical representation effectively resolves visual ambiguity and stage disorientation in long-horizon settings, offering a robust solution for real-world manipulation under partial observability. \red{Baseline results are adopted from EventVLA~\citep{yang2026eventvla}.}


\subsection{Real-Robot Experiments}
\label{real}

\begin{figure}[t]
    \centering
    \includegraphics[width=\linewidth]{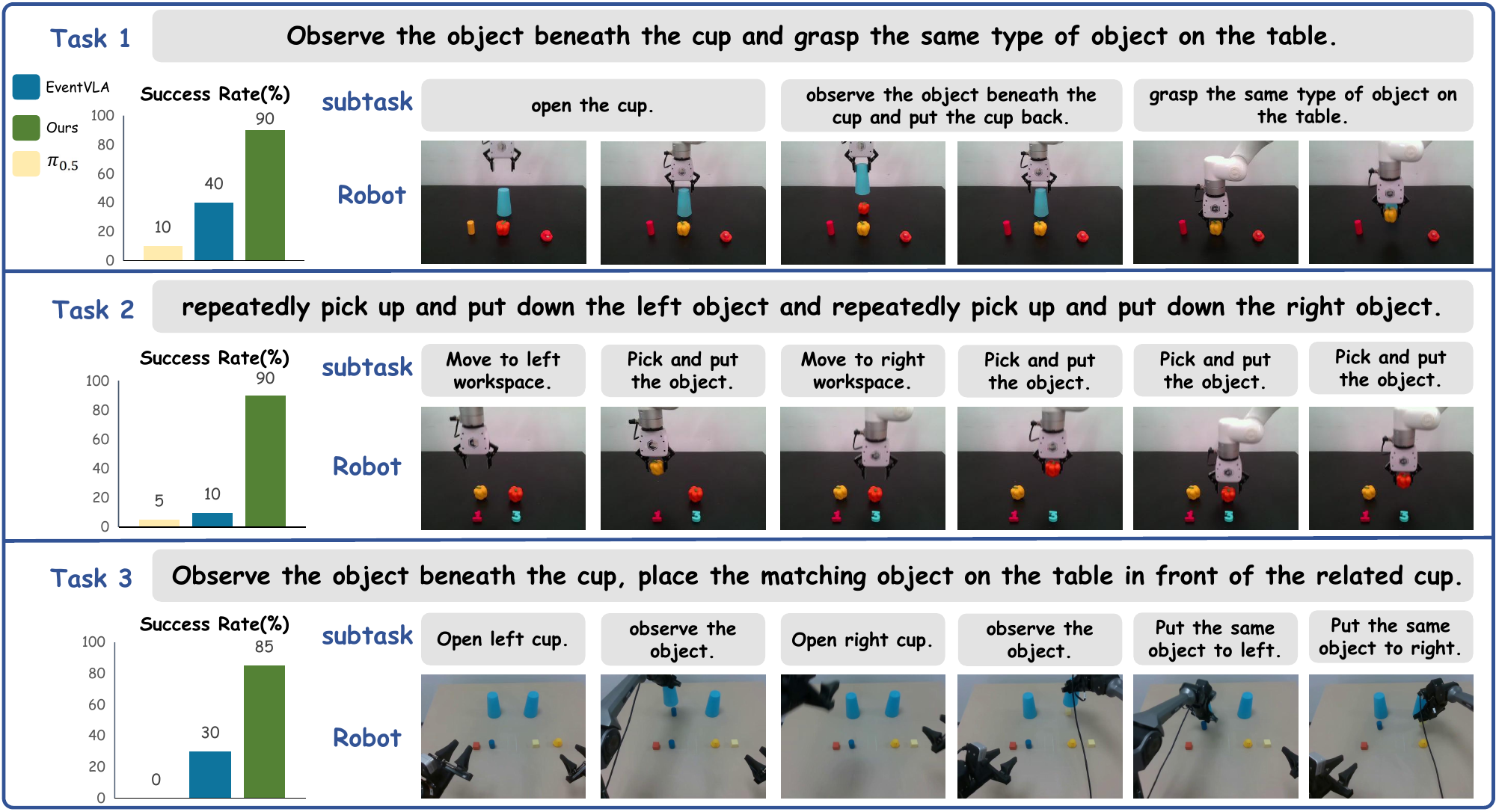} 
    \vspace{-10pt}
    \caption{Right: Real-world tasks (Find Related Object, Pick Double X Times, Find Two Same Objects) on xArm and PiperX. Left: \method{} vs. $\pi_{0.5}$ and EventVLA.}

    \label{fig:real-robot}
\end{figure}

\textbf{Setup in Real-World Evaluation:} To assess the real-world performance of \method{}, we design three manipulation tasks: \circled{1} \textbf{Find Related Object:} uncover a cup, identify the hidden object, and grasp a matching object on the table, \circled{2} \textbf{Pick Double X Times:} repeatedly pick and place objects in two workspaces, and \circled{3} \textbf{Find Two Same Objects:} uncover two cups and place matching objects to the corresponding cups. We compare \method{} against $\pi_{0.5}$ and EventVLA. For each task, we collect 100 demonstrations and evaluate over 20 rollout trials. Details of the experimental setup are provided in Appendix~\ref{app:real_robot}. The results are summarized in Fig.~\ref{fig:real-robot}.

The results show that \method{} substantially outperforms others on all three tasks. We find that \method{}'s language memory and visual memory consistently make correct predictions, while failures mainly stem from low-level execution errors. In contrast, $\pi_{0.5}$ performs worse without memory augmentation, which is critical for cross-step information association. EventVLA exhibits distinct failures: \red{in \textit{Pick Double X Times}, smaller numbered blocks than in simulation make digit recognition harder}; in the other two tasks, occlusion and distractors hinder spatial discrimination. These results highlight the advantages of \method{} in modeling language and visual memory. \red{Adaptive visual perception, such as AdaptiveNN~\citep{wang2025adaptivenn}, offers a complementary approach to fine-grained visual recognition.}



\subsection{Ablation and Analysis for \method{}}
\label{analysis}

To further understand the contributions of individual components in \method{}, we conduct ablation studies along \red{four} aspects: memory representation, memory granularity, memory update mechanisms, and historical memory retrieval. We address \red{four} key questions: (1) What roles do language and visual memory play? (2) Why are both scene-level and object-level visual memory needed? (3) Can the completion classifier reliably drive memory updates? \red{(4) Can the Planner accurately identify relevant historical sources, and how effective is selective memory retrieval? Additional ablation details and analyses are provided in Appendix~\ref{app:additional_experiments}.}

\subsubsection{Component Ablation of Language and Visual Memory}

\hyt{\method{} uses language memory to record completed subtasks and visual memory to preserve historical evidence not captured by language. \red{To investigate the contributions of these two memory modalities, we construct two variants: (1) w/o LM, which removes language memory and source indices, leaving the Planner to rely on current observations and instructions while the Executor uses all visual memories} and (2) w/o VM, which removes visual memory.}
\hyt{We evaluate these variants on representative tasks: \textit{Observe and Pick Up} emphasizes historical object identity and visual appearance, while \textit{Pick Objects in Order} and \textit{Swap T} involve different forms of visual and task-stage history.}

\begin{table}[htbp]
\centering
\small
\setlength{\tabcolsep}{6pt}
\caption{\red{Memory Modality Ablation.}}
\label{tab:ablation_me}
\begin{tabular}{lccc}
\toprule
Method & \shortstack{Observe and\\Pick Up} & \shortstack{Swap\\T} &
\shortstack{Pick Objects\\in Order} \\
\midrule
\rowcolor{blue!10} \textbf{\method{}} & \textbf{74} & \textbf{83} & \textbf{96} \\
w/o LM    & 70         & 77         & 0         \\
w/o VM    & 3           & 6           & 66          \\
\bottomrule
\end{tabular}
\end{table}

\red{As shown in Table~\ref{tab:ablation_me}, removing language memory while retaining visual memories slightly reduces performance on the first two tasks but fails on Pick Objects in Order, highlighting the role of language memory in tracking task progress and subtask order. Removing visual memory sharply reduces performance on the first two tasks, while ordering remains feasible through language progress tracking. These results show that language and visual memory are complementary rather than redundant.}

\subsubsection{Ablation of Dual-Granularity Memory}

\begin{table}[htbp]
\centering
\small
\setlength{\tabcolsep}{6pt}
\caption{\red{Ablation on Dual-Granularity Memory.}}
\label{tab:ablation_vr}
\begin{tabular}{lccc}
\toprule
Method & \shortstack{Swap\\T} &
\shortstack{Pick Objects\\in Order} & \shortstack{Observe and\\Pick Up} \\
\midrule
Scene-only        & 24 & 73  & 13 \\
Object-only       & 64 & 94   & 46  \\
\rowcolor{blue!10} \textbf{\method{}}  & \textbf{83} & \textbf{96}  & \textbf{74} \\
\bottomrule
\end{tabular}
\end{table}

\hyt{\method{} employs visual memory at different granularities to preserve both scene-level context and object-level details. Scene memory recovers the overall spatial layout while object memory preserves the appearance, identity, and local spatial information of individual targets. To investigate the necessity of the dual-granularity design, we compare two variants: (1) Scene-only: retains only scene memory; (2) Object-only: retains only object memory.}

\hyt{As shown in Table~\ref{tab:ablation_vr}, both individual granularities provide performance gains, but their advantages vary across different tasks. Using both granularities achieves the most stable overall performance, demonstrating that scene-level and object-level memory are complementary rather than redundant and capture different types of historical dependencies. Additional ablations on spatial encoding precision and object segmentation refinement are provided in Appendix~\ref{app:additional_ablation}, further examining the impact of spatial representation and object boundary quality on visual memory.}

\subsubsection{Reliability Analysis of the Completion Classifier}



\red{The subtask completion classifier detects completion and triggers language and visual memory updates. Since memory updates depend on its predictions, incorrect decisions can cause premature or delayed updates, affecting subsequent planning and execution. To evaluate the importance of completion-driven memory updates, we compare \method{} with three variants: (1) Oracle Completion, which uses ground-truth completion signals derived from simulator physical states to trigger memory updates; (2) Subtask-specific Median, which uses the median execution length of the closest matching subtask type in the training set as the update interval; and (3) Global Average, which uses a fixed update interval computed from the average ratio of total execution steps to the number of subtasks in the training set. Further implementation details are provided in Appendix~\ref{app:completion_details}.}

\begin{table}[htbp]
\centering
\small
\setlength{\tabcolsep}{6pt}
\caption{\red{Analysis of the Completion Classifier.}}
\label{tab:ablation_cl}
\begin{tabular}{lccc}
\toprule
Method & \shortstack{Press\\Button} & \shortstack{Rearrange\\Blocks} & \shortstack{Cover\\Blocks} \\
\midrule
Oracle Completion & \textbf{96} & \textbf{99} & \textbf{99} \\
\rowcolor{blue!10} \textbf{\method{}} & 87 & 93 & 96 \\
Subtask-specific Median & 81 & 90 & 95 \\
Global Average & 45 & 70 & 84 \\
\bottomrule
\end{tabular}%
\end{table}


\red{As shown in Table~\ref{tab:ablation_cl}, Subtask-specific Median provides a competitive alternative to completion-driven memory updates, achieving performance close to \method{} across all three tasks. In contrast, Global Average performs poorly when subtask execution lengths vary considerably, particularly on \textit{Press Button} and \textit{Rearrange Blocks}. While the performance gains over Subtask-specific Median are modest, the completion classifier enables adaptive memory updates based on actual execution progress rather than predefined intervals.}

\subsubsection{Effectiveness of Historical Memory Retrieval}
\begin{table}[htbp]
\centering
\small
\setlength{\tabcolsep}{6pt}
\caption{\red{Ablation study of historical memory retrieval strategies.}}
\label{tab:ablation_retrieval}
\begin{tabular}{lcc}
\toprule
Method & \shortstack{Swap\\T} & \shortstack{Pick Objects\\in Order} \\
\midrule
Oracle Source & \textbf{84} & \textbf{96} \\
\rowcolor{blue!10} \textbf{\method{}} & 83 & \textbf{96} \\
Recent-$k$ & 10 & 60 \\
Random-$k$ & 40 & 23 \\
All History & 71 & 45 \\
\bottomrule
\end{tabular}%
\end{table}


\red{To evaluate the effectiveness of selective historical memory retrieval, we conduct an ablation study using different memory source selection strategies. Specifically, we compare \method{} with four variants: (1) Oracle Source, which uses ground-truth historical source indices, object bounding boxes, and corresponding object crops instead of Planner predictions; (2) Recent-$k$, which retrieves the most recent $k$ memory entries; (3) Random-$k$, which randomly selects $k$ historical entries; and (4) All History, which provides all available historical memories without selective retrieval. The value of $k$ is task-dependent, with detailed experimental settings provided in Appendix~\ref{app:retrieval_details}.}


\red{As shown in Table~\ref{tab:ablation_retrieval}, \method{} achieves performance comparable to Oracle Source. In contrast, Recent-$k$, Random-$k$, and All History exhibit substantial performance degradation. These results suggest that the Planner can effectively identify task-relevant historical sources, while selective retrieval provides greater practical benefits than simply using recent, random, or all available historical memories.}

\subsection{Failure Mode Analysis}

\hyt{Finally, we categorize all failed rollouts of \method{} across RMBench and RoboTwin-MeM into five types: planning errors, manipulation errors, classifier errors, memory errors, and other errors.}


\begin{figure}[htbp]
    \centering
    \includegraphics[width=0.52\linewidth]{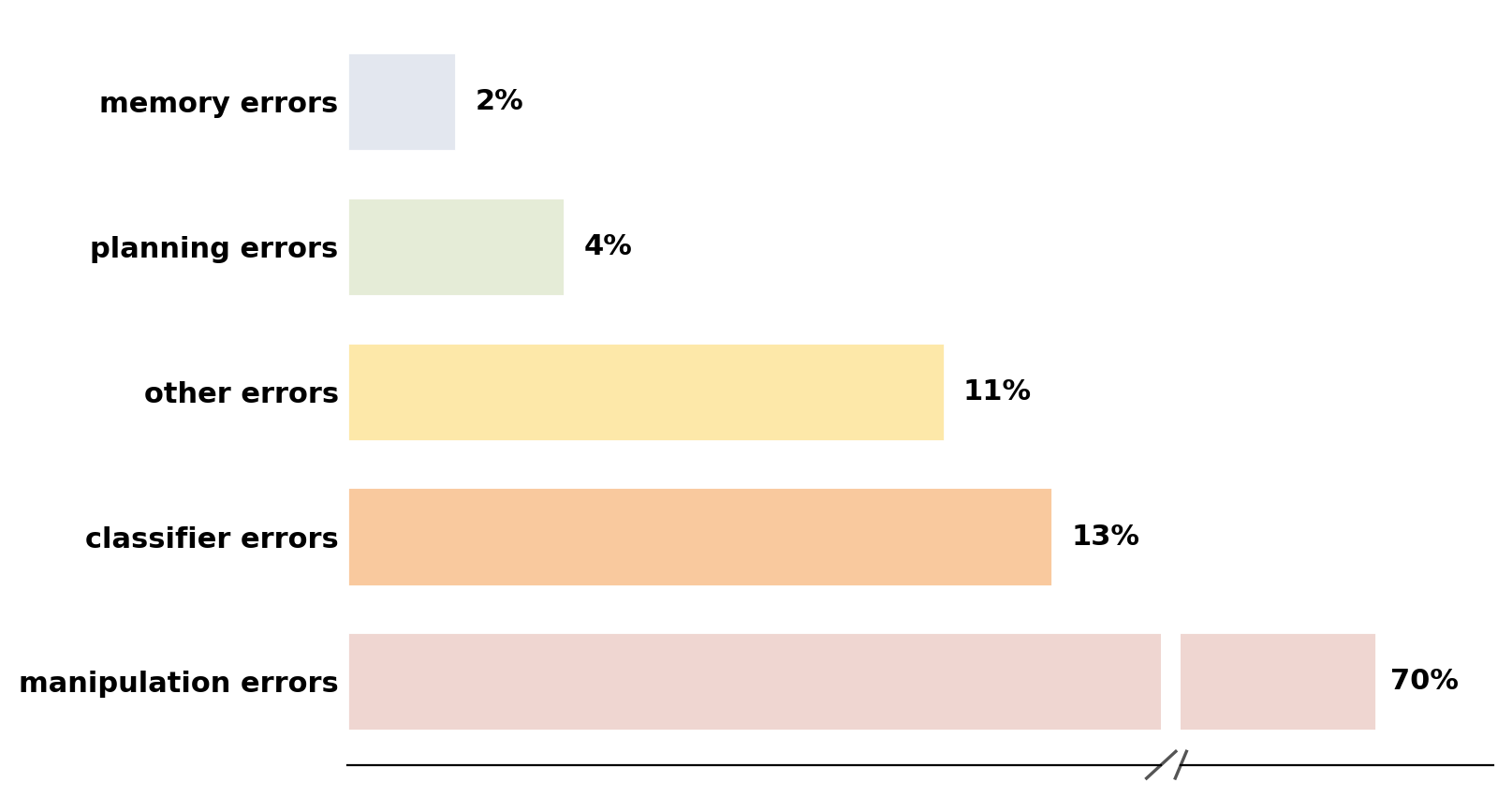}
    \caption{Analysis on Failure Modes.}
    \label{fig:failure_pie_sim}
\end{figure}

\red{
Fig.~\ref{fig:failure_pie_sim} presents the distribution of failure modes across RMBench and RoboTwin-MeM. Manipulation errors account for the largest proportion of failures, particularly in \textit{Battery Try}, indicating that low-level execution remains a major challenge. In contrast, planning errors are less frequent and mainly observed in \textit{Press Button}, while classifier errors are distributed across multiple tasks. Memory errors occur rarely and are concentrated in \textit{Observe and Pick Up}. Other errors primarily arise in \textit{Find Seal and Seal Stamp}, where strict task constraints increase sensitivity to execution deviations. Overall, these findings indicate that the primary performance bottleneck of \method{} lies in low-level manipulation accuracy rather than historical memory management, highlighting the importance of reliable action execution for successful task completion.
 }


\subsection{Qualitative Example: On-Demand Retrieval in \method{}}
\label{sec:qualitative_retrieval}

\begin{figure}[t]
\centering
\includegraphics[width=\linewidth]{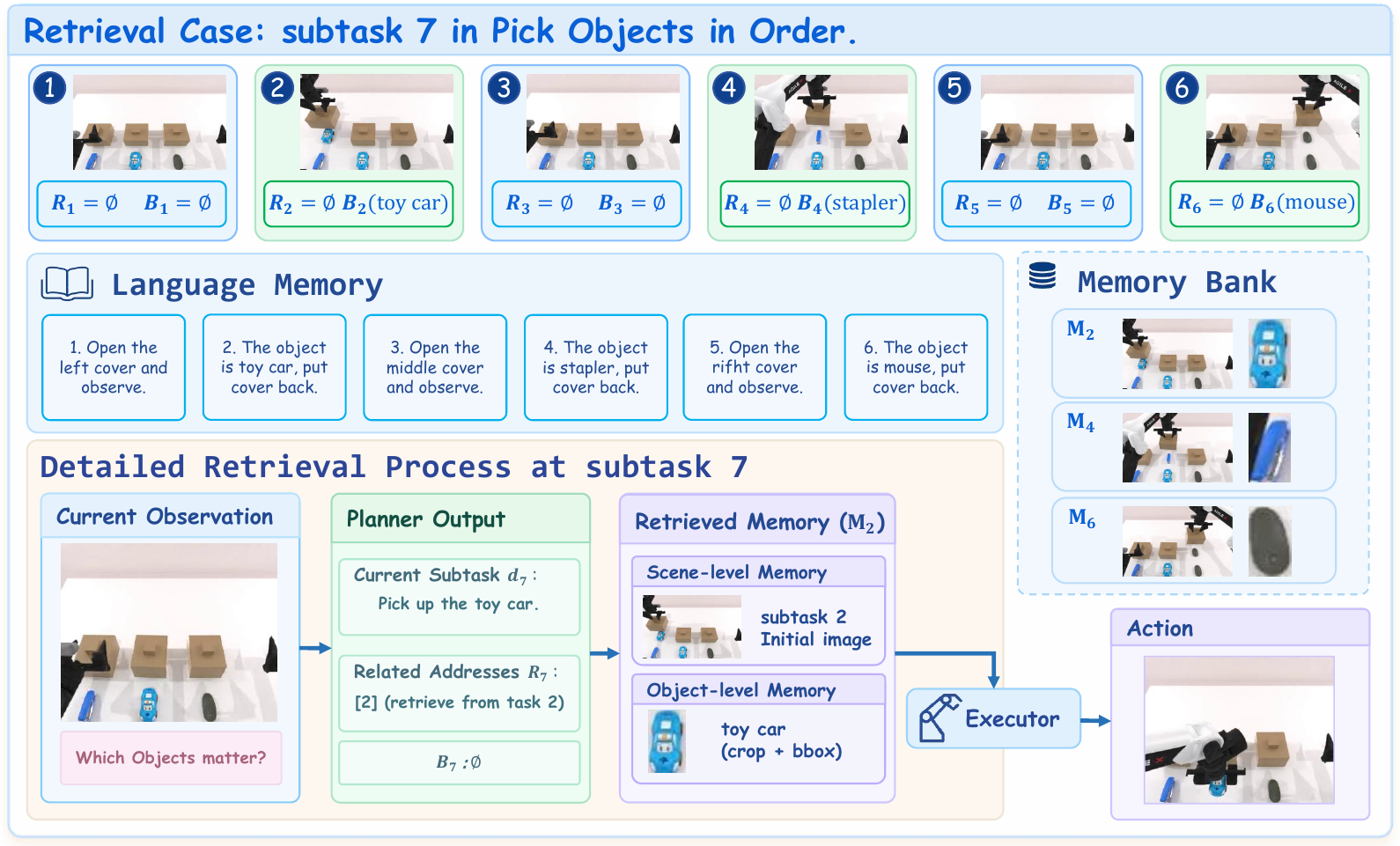}
\vspace{-10pt}
\caption{Example of retrieval in the \textit{Pick Objects in Order}.}
\label{fig:retrieval_case}
\vspace{-10pt}
\end{figure}


To further illustrate how \method{} performs retrieval in a concrete task, Fig.~\ref{fig:retrieval_case} presents a \textit{Pick Objects in Order} example. \red{Before executing the seventh subtask, \method{} has accumulated historical memories from the preceding six subtasks. Based on the current task progress and recorded history, the Planner identifies the second subtask as a relevant historical source and retrieves its associated visual memory to support the subsequent decision of the VLA Executor.}

\section{Limitations}


\red{Despite its effectiveness, \method{} has several limitations. First, the Planner and memory modules introduce additional computational overhead, while longer task histories may increase storage and retrieval costs. Second, the framework depends on accurate historical source selection and visual perception, making it sensitive to planning errors and missing fine-grained visual details. Finally, low-level manipulation accuracy remains a major bottleneck, particularly in fine-grained tasks, and generalization to open-ended environments and diverse robotic embodiments remains to be explored.}

\section{Conclusion}

In this paper, we presented \method{}, a hierarchical memory framework for history-dependent robotic manipulation that links task progress to historical visual evidence via a closed-loop Plan--Retrieve--Execute--Update process. \red{By integrating structured language memory with dual-granularity visual memory, \method{} supports explicit task-progress tracking and on-demand retrieval of task-relevant scene- and object-level evidence, rather than relying solely on recent observations or unfiltered historical information.} It achieves average success rates of 84.0\% on RMBench, 95.8\% on RoboTwin-MeM, and 88.3\% on three real-world tasks. \red{Further ablation studies highlight the contributions of complementary memory representations, dual-granularity visual evidence, selective historical retrieval, and completion-driven memory updates. These findings suggest that effective history-dependent manipulation requires not only retaining past observations but also identifying relevant evidence and updating memory according to task progress.}

\bibliography{iclr2027_conference}

\clearpage
\appendix

\section{Training Details}
\label{app:training}

This section provides the training details and hyperparameters for the three core modules of \method{}: the high-level Planner, the low-level VLA Executor, and the subtask Completion Classifier. All models are trained on NVIDIA A800 GPUs using a single-task training strategy. For the low-level VLA, the Qwen3-VL encoder and DINOv3 backbone are frozen, and their outputs are precomputed and cached to avoid repeated visual encoding during training.

\subsection{High-Level Planner Training}
\label{app:planner_params}

The high-level Planner is fine-tuned from \textbf{Qwen3-VL-8B-Instruct} via Low-Rank Adaptation (LoRA) with supervised fine-tuning. The training objective is to enable the Planner to infer the current subtask, relevant historical memory indices, and task-relevant object regions from the current observation and language memory. To ensure that each subtask is associated with appropriate visual evidence, we re-segment the subtask boundaries for a portion of the training data. A separate LoRA adapter is trained for each task using LLaMA-Factory. The key hyperparameters are summarized in Table~\ref{tab:planner_params}.

\begin{table}[htbp]
\centering
\footnotesize
\caption{Hyperparameters for fine-tuning the high-level Planner.}
\label{tab:planner_params}
\begin{tabular}{l c}
\toprule
\textbf{Configuration} & \textbf{Value} \\
\midrule
Base model & Qwen3-VL-8B-Instruct \\
Fine-tuning method & LoRA SFT \\
LoRA rank & 8 \\
LoRA target modules & all linear layers \\
Template & qwen3\_vl\_nothink \\
Optimizer & AdamW \\
Learning rate & \(1.0 \times 10^{-4}\) \\
LR scheduler & Cosine decay with warmup \\
Warmup ratio & 0.1 \\
Global batch size & 16 \\
Training epochs & 25 \\
Numerical precision & bfloat16 \\
Gradient clipping & None (default) \\
Weight decay & 0.0 \\
\bottomrule
\end{tabular}
\end{table}

\subsection{Low-Level VLA Policy Training}
\label{app:vla_params}

The low-level VLA Executor uses \textbf{Qwen3-VL-4B-Instruct} as the vision-language encoder, combined with a Diffusion Transformer (DiT) backbone and a flow-matching action head. The policy generates continuous action chunks conditioned on the current subtask and the retrieved historical visual memory. During training, the Qwen3-VL encoder and DINOv3 backbone are frozen, and their outputs are precomputed and cached to improve training efficiency.

The low-level VLA uses an action horizon of \(H=30\) and an 8-frame state history. For each training sample, a noise $\epsilon$ and diffusion time $t$ are sampled from a Beta distribution. The noisy action trajectory is constructed accordingly, and the model predicts the velocity target $v^* = a-\epsilon$, which is optimized using mean squared error. The Completion Classifier is trained independently and no classifier loss is jointly optimized during VLA training. The key training hyperparameters are summarized in Table~\ref{tab:vla_params}.

\begin{table}[htbp]
\centering
\footnotesize
\caption{Hyperparameters for training the low-level VLA policy.}
\label{tab:vla_params}
\begin{tabular}{l c}
\toprule
\textbf{Configuration} & \textbf{Value} \\
\midrule
Vision-language encoder & Qwen3-VL-4B-Instruct \\
Action model & Diffusion Transformer (DiT) \\
Action head & Flow matching \\
Action horizon \(H\) & 30 \\
State history length & 8 frames \\
Qwen encoder & Frozen \\
DINOv3 backbone & Frozen \\
Optimizer & AdamW \\
Base learning rate (projection layers \& DiT) & \(1.0 \times 10^{-5}\) \\
Action head learning rate & \(1.0 \times 10^{-4}\) \\
LR scheduler & Cosine decay with linear warmup \\
Warmup ratio & 0.05 \\
Global batch size & 448 \\
Training iterations & 30,000 \\
Gradient clipping norm & 2.5 \\
Weight decay & 0.005 \\
Optimizer momentum & \(\beta_1=0.9,\ \beta_2=0.999\) \\
Precision (encoder) & bfloat16 \\
Precision (others) & float32 \\
Image resolution & \(224\times224\) \\
\bottomrule
\end{tabular}
\end{table}

\subsection{Subtask Completion Classifier Training}
\label{app:classifier_params}

The subtask Completion Classifier is an independent temporal binary classification model that determines whether the current subtask is near completion. It reuses the precomputed Qwen features and robot-state history from the low-level VLA pipeline. Specifically, each frame is represented by 2 image tokens and 4 text tokens from Qwen3-VL, together with a normalized robot state vector. Features from the most recent 8 frames are projected into a 512-dimensional space and processed by a 3-layer Transformer encoder, followed by a classification head that predicts the completion logit.

The training objective is \texttt{BCEWithLogitsLoss} with a positive class weight of 2.0. Positive samples are generally annotated as the last 4 frames of each re-segmented subtask, while all other frames are treated as negative samples. For certain tasks, the positive interval is extended according to the task-specific completion condition. The key training hyperparameters are summarized in Table~\ref{tab:classifier_params}.

\begin{table}[htbp]
\centering
\footnotesize
\caption{Hyperparameters for training the subtask Completion Classifier.}
\label{tab:classifier_params}
\begin{tabular}{l c}
\toprule
\textbf{Configuration} & \textbf{Value} \\
\midrule
Input window length & 8 frames \\
Image tokens per frame & 2 \\
Text tokens per frame & 4 \\
State dimensionality & 16 \\
Projection dimension & 512 \\
Transformer layers & 3 \\
Attention heads & 8 \\
Optimizer & AdamW \\
Learning rate & \(1.0 \times 10^{-4}\) \\
LR scheduler & Cosine decay with warmup \\
Warmup ratio & 0.1 \\
Global batch size & 64 \\
Training epochs & 50 \\
Loss function & BCEWithLogitsLoss \\
Positive class weight & 2.0 \\
Gradient clipping norm & 1.0 \\
Weight decay & 0.01 \\
Numerical precision & float32 \\
\bottomrule
\end{tabular}
\end{table}

During deployment, a subtask transition is triggered only when the completion probability exceeds a predefined threshold for two consecutive time steps, which reduces premature transitions caused by transient predictions. The training and validation sets are strictly separated according to the task settings of RMBench and RoboTwin-MeM. The same hyperparameter configuration is used across all tasks.

\section{Planner Prompt Template}
\label{app:planner_prompt}

The high-level planner uses the following structured prompt during both training and inference. The placeholder fields are dynamically filled from the episode context: "global\_goal" specifies the global task description, "completed\_tasks" lists the tasks that have been completed so far, and "allowed\_task\_indices" indicates the indices of related subtasks that can be retrieved. The output follows the Qwen-style normalized coordinates in the range [0, 1000]. When no visual residuals need to be recorded, an empty array is returned.

\begin{tcolorbox}[
colback=gray!10!white,
colframe=gray!70!black,
arc=4pt,
boxrule=0.8pt,
left=8pt,
right=8pt,
top=8pt,
bottom=8pt,
title={Planner Prompt with Bounding Box Output},
colbacktitle=gray!75!black,
coltitle=white,
fonttitle=\bfseries,
boxed title style={
  boxrule=0pt,
  colframe=gray!75!black,
  colback=gray!75!black,
  arc=4pt
}
]
\small
Given the current observation image, the global goal, and the completed tasks,
predict the next subtask.

The robot should retrieve memory only when the current observation does NOT
contain enough information to reliably execute the predicted next subtask.

A completed task is related ONLY IF:
1. some task-relevant object states, arrangements, or action results are not
   fully visible or inferable from the current observation image;
2. the completed task memory provides the missing information needed for the
   predicted next subtask.

If the current observation already contains sufficient information for the
predicted next subtask, do NOT retrieve memory.

Global goal: [global\_goal]

Completed tasks:
[completed\_tasks]

Allowed completed task indices: [allowed\_task\_indices]

Return only valid JSON in the following schema:
\begin{verbatim}
{
  "next_subtask": "short subtask text",
  "related_task_indices": [integer task indices],
  "bbox_list": [
    {
      "object_role": "semantic role of the object",
      "bbox_2d": [x1, y1, x2, y2]
    }
  ]
}
\end{verbatim}

The \texttt{related\_task\_indices} field must contain only integers from the allowed
completed task indices.

The \texttt{bbox\_list} field must contain only currently visible and task-relevant
objects whose visual information should be preserved for a later subtask.
The \texttt{bbox\_2d} coordinates must use absolute \textit{xyxy} coordinates normalized to
the range \([0, 1000]\). If no object needs to be recorded, return an empty
JSON array for \texttt{bbox\_list}.
\end{tcolorbox}

\section{Simulation Task Descriptions}
\label{app:sim_tasks}

This section provides the task descriptions and average episode lengths for the simulation benchmarks used in our experiments. All tasks are evaluated over 100 rollouts per task, with each model trained on 50 demonstration episodes.
RMBench tasks are listed in Table~\ref{tab:rmbench_tasks}, and RoboTwin-MeM tasks are listed in Table~\ref{tab:robotwin_mem_tasks}.

\begin{table*}[t]
\centering
\footnotesize
\caption{Task descriptions and average episode lengths for RMBench.}
\label{tab:rmbench_tasks}
\begin{tabularx}{\textwidth}{l X r}
\toprule
\textbf{Task Name} & \textbf{Description} & \textbf{Avg. Steps} \\
\midrule
Observe and Pick Up & A reference object is placed on a shelf, and multiple objects are placed on the table. The robot first observes the reference object while remaining stationary. After the reference object is hidden, the robot must pick up the matching object from the table. & 150 \\
Rearrange Blocks & Two pads and a button are placed on the table. One block is positioned between the two pads, and another block is placed on one of the pads. The robot moves the middle block onto a pad, presses the button, and then moves the other block to the middle position. & 403 \\
Put Back Block & Four pads are arranged around a central position, with one block placed on one of the pads. The robot moves the block to the center, presses the button, and then returns the block to its original pad. & 352 \\
Swap Blocks & Three pads and a button are placed on the table, with two blocks placed on different pads. The robot uses the empty pad to swap the positions of the two blocks and then presses the button. & 601 \\
Swap T & Two T-shaped blocks with different colors are placed on the table. The robot picks up both blocks and swaps their positions and orientations. & 344 \\
Battery Try & Two batteries with random orientations and a dual-slot battery holder are placed on the table. The robot repeatedly attempts different insertion orders, placing both batteries into the holder with the correct orientations until the insertion succeeds. & 671 \\
Blocks Ranking Try & Three blocks of different colors are randomly arranged on the table, along with a button. The robot repeatedly attempts different block arrangements and presses the button to confirm until the correct ordering is achieved. & 1476 \\
Cover Blocks & Three colored blocks (red, green, blue) and three covers are placed on the table. The robot covers the blocks from left to right, then uncovers them in red–green–blue order and returns the covers to their original positions. & 1023 \\
Press Button & Three buttons (left, middle, right) and two single-digit number tiles are placed on the table. The robot presses the left button the number of times indicated by the left digit, presses the middle button the number of times indicated by the right digit, and then presses the right button to confirm. & 527 \\
\bottomrule
\end{tabularx}
\end{table*}

\begin{table}[t!]
\caption{Task descriptions and average episode lengths for RoboTwin-MeM.}
\label{tab:robotwin_mem_tasks}
\centering
\footnotesize
\begin{tabularx}{\columnwidth}{l X r}
\toprule
\textbf{Task Name} & \textbf{Description} & \textbf{Avg. Steps} \\
\midrule
Pick the Unhidden Block & Open the covers one by one to identify the hidden colors, close them after inspection, then pick up the visible block whose color is not hidden. & 699 \\
Rearrange Blocks Hard & Move a chosen block from its mat to the center and press the button, return the same block to its mat and press again, then move the other block to the center and press once more. & 879 \\
Pick Objects in Order & Open the covers one by one to observe the objects inside, close them after inspection, then pick up the objects in the observed order. & 1124 \\
Find Seal and Seal Stamp & Open the covers one by one to find and take out the seal, close the cover after inspection, stamp with it, then return it under its original cover. & 1338 \\
Put Back Block Hard & For each row, move the center block to a randomly selected outer pad in the same row, move the arm back, return the block to the center, move the arm back again, and press the button. Finally, move both blocks back to the same outer pads they first visited, then press the button. & 1468 \\
Cover Blocks Hard & Open the covers one by one, close them after inspection, then reopen them in the order: red, green, blue, yellow. & 1544 \\
\bottomrule
\end{tabularx}
\end{table}

\section{Real-Robot Experimental Details}
\label{app:real_robot}

\subsection{Robot Platforms}

\textbf{xArm single-arm platform.}
The xArm platform used in our experiments is an xArm manipulator equipped with a parallel-jaw gripper. Each action is represented by a 7-dimensional vector consisting of a 6-dimensional end-effector pose delta $(x,y,z,r,p,y)$ and one gripper command. A head-mounted RGB camera provides visual observations of the workspace. The demonstrations are recorded at 15 Hz. 

\textbf{PiperX dual-arm platform.}
The PiperX platform consists of two 6-DoF Piper arms mounted on a common base, each equipped with an independent gripper. Each arm is represented by six joint-position
commands and one gripper command, resulting in a 14-dimensional bimanual action representation. The platform provides front and wrist-camera RGB observations; all three baselines are trained using only the front camera. The demonstrations are recorded at 30 Hz. The exact physical workspace dimensions are not specified in the dataset metadata. 

\subsection{Real-World Task Definitions}

We design three non-Markovian manipulation tasks to evaluate memory-dependent decision making under real-world perceptual disturbances. Each task requires the robot to retain information that becomes unavailable in the current observation.

\textbf{Task 1: Find Related Object.} This task evaluates object-identity memory and is performed on the single-arm xArm platform. At the beginning of each episode, the robot is required to open a cover, observe the object underneath, and then close the cover. Three different objects are placed on the table, each differing from the object under the cover, but one of them belongs to the same category as the object under the cover. The robot must select and retrieve the object that is most visually related to the previously observed target. Success is defined as correctly grasping and lifting the target-matching object. The task requires the robot to retain fine-grained visual attributes of the target and compare them against distractors after the target has disappeared from view.

\textbf{Task 2: Pick Double X Times.} This task evaluates task-progress memory and is performed on the single-arm xArm platform. At the start of each episode, the robot observes two number blocks placed in the workspace, each displaying a digit between 1 and 5. Unlike the simulation setting where the numbers are clearly visible over a large range, the numbers in the real-world images are much smaller, requiring the model to possess stronger visual perception capabilities. The robot must then infer how many times it needs to perform a specific object-manipulation operation based on the displayed numbers.

\textbf{Task 3: Find Two Same Objects.} This task evaluates multi-object memory and is performed on the dual-arm PiperX platform. In the environment, there are two covers and four distinct objects placed on the table. The robot must first open each of the two covers one by one, observe the objects underneath, and remember them. The covers are then closed, and the robot must grasp the corresponding objects and place them in front of their matching covers. This task requires the robot to remember the appearance of multiple target objects and complete the corresponding grasping and placement operations.

\section{Additional Ablation Studies}
\label{app:additional_ablation}

\subsection{Spatial Encoding Precision}

\begin{table}[htbp]
\centering
\small
\setlength{\tabcolsep}{6pt}
\caption{Effect of spatial encoding.}
\label{tab:spatial_encoding}
\begin{tabular}{@{}lcc@{}}
\toprule
Method & \shortstack{Observe and \\Pick Up} & \shortstack{Swap \\T} \\
\midrule
Fourier (d=8) & 47 & 72 \\
\rowcolor{blue!10} \textbf{Fourier (d=4)}  & \textbf{74} & \textbf{83} \\
Learnable positional & 33 & 45 \\
No spatial encoding & 16 & 20 \\
\bottomrule
\end{tabular}
\end{table}

\hyt{Object-level visual memory must preserve not only object appearance but also its spatial location in the historical scene. Therefore, \method{} employs Fourier features to encode the bounding boxes of object memory. We compare four spatial encoding strategies: (1) Fourier features with the default dimension (d=4), (2) higher-dimensional Fourier features with (d=8), (3) learnable positional embeddings, (4) no spatial encoding. Experiments are conducted on \textit{Observe and Pick Up} and \textit{Swap T}, which place strong demands on spatial information.}

\hyt{As shown in Table~\ref{tab:spatial_encoding}, the default Fourier encoding (d=4) achieves the best performance on both tasks, reaching 74\% and 83\%, respectively. Increasing the Fourier feature dimension to (d=8) decreases performance to 47\% and 72\%, while learnable positional embeddings and the absence of spatial encoding lead to further degradation. These results demonstrate the importance of accurately representing historical spatial information for visual memory. Meanwhile, higher-dimensional spatial encoding does not necessarily provide better spatial generalization; excessive sensitivity to spatial variations may instead lead to overfitting to subtle positional changes. Therefore, effective spatial representation requires a balance between spatial precision and generalization.}

\subsection{Object Segmentation Refinement}

\hyt{When constructing object-level memory, the planner first generates coarse bounding boxes, which are subsequently refined by SAM3 to obtain more accurate object boundaries. This refinement reduces background interference in the object representation while providing more precise spatial anchors. We compare two settings: (1) SAM3 refinement: refines the planner-generated bounding boxes using SAM3; (2) Raw crops: directly uses the original crops generated by the planner.}

\begin{table}[htbp]
\centering
\small
\setlength{\tabcolsep}{6pt}
\caption{Effect of segmentation refinement.}
\label{tab:segmentation}
\begin{tabular}{@{}lcc@{}}
\toprule
Method & \shortstack{Observe and \\Pick Up} & \shortstack{Swap\\ T} \\
\midrule
\rowcolor{blue!10} \textbf{SAM3 refinement} & \textbf{74} & \textbf{83} \\
Raw crops & 63 & 71 \\
\bottomrule
\end{tabular}
\end{table}

\hyt{As shown in Table~\ref{tab:segmentation}, SAM3 refinement achieves 74\% and 83\% on \textit{Observe and Pick Up} and \textit{Swap T}, respectively, whereas raw crops reduce the performance to 63\% and 71\%. These results indicate that the quality of visual memory depends not only on whether historical visual information is preserved, but also on the spatial purity and boundary accuracy of the retrieved evidence. More accurate segmentation improves both object appearance representation and subsequent spatial localization.}

\subsection{Prompt Sensitivity Analysis}
\label{app:prompt_sensitivity}

\begin{table}[htbp]
\centering
\small
\setlength{\tabcolsep}{6pt}
\caption{Analysis of prompt sensitivity.}
\label{tab:prompt_sensitivity}
\begin{tabular}{lccc}
\toprule
Prompt Setting & \shortstack{Swap\\T} &
\shortstack{Pick Objects\\in Order} &
\shortstack{Press\\Button} \\
\midrule
\rowcolor{blue!10} \textbf{Original Prompt} & \textbf{83} & \textbf{96} & \textbf{87} \\
Reduced Prompt & 83 & 94 & 87 \\
    Simplified Prompt & 80 & 90 & 84 \\
\bottomrule
\end{tabular}%
\end{table}

\red{To evaluate the sensitivity of \method{} to prompt variations, we keep the LoRA-tuned Planner and VLA weights fixed and modify only the inference-time prompt. We compare three settings: (1) Original Prompt, which uses the original training template; (2) Reduced Prompt, which removes the first two introductory paragraphs; and (3) Simplified Prompt, which removes detailed explanations of fields such as \texttt{related\_task\_indices}, retaining only the essential instructions from \texttt{Global goal} to \texttt{Return only valid JSON in the following schema:} and the required output schema. All settings preserve the task instructions, historical information, and output structure.}


\red{As shown in Table~\ref{tab:prompt_sensitivity}, the LoRA-tuned Planner demonstrates a degree of robustness to the evaluated prompt variations, although more substantial prompt simplification leads to a slight performance decline. This may be attributed to fine-tuning on a fixed prompt template, which encourages adaptation to its instruction structure and field descriptions. Therefore, maintaining a consistent prompt format between training and inference is recommended, while incorporating diverse prompt templates during fine-tuning could further improve adaptability to different prompt formulations.}

\subsection{Memory Bank Capacity and Scalability}
\label{app:memory_capacity}


\red{The Memory Bank in \method{} dynamically accumulates historical visual evidence as subtasks are completed, without a predefined upper limit on the number of stored entries. In our evaluated tasks, the Executor typically retrieves no more than three task-relevant historical memory entries per action prediction, limiting the amount of historical information provided to the policy.}

\subsection{Inference Efficiency Analysis}
\label{app:inference_efficiency}


\red{To evaluate the computational overhead introduced by Visual Memory, we compare \method{} with a variant without Visual Memory on Swap T. The component-wise inference latency is reported in Table~\ref{tab:inference_efficiency}.}

\begin{table}[htbp]
\centering
\small
\setlength{\tabcolsep}{6pt}
\caption{Inference efficiency analysis.}
\label{tab:inference_efficiency}
\begin{tabular}{lcc}
\toprule
Module & OnCue & \shortstack{w/o Visual\\Memory} \\
\midrule
Memory Encoding & 47.40 ms & 0.47 ms \\
DiT Action Chunk & 92.97 ms & 68.41 ms \\
\shortstack[l]{Planner (Subtask Transition)} & 2.08 s & 1.79 s \\
\bottomrule
\end{tabular}%
\end{table}


\red{As shown in Table~\ref{tab:inference_efficiency}, Visual Memory introduces additional computational overhead in memory encoding and action prediction. Each DiT inference generates an action chunk of 30 actions, while the Planner is invoked only at subtask transitions rather than at every action prediction. Under the evaluated execution setting, \method{} achieves an execution frequency of 1.93 Hz, compared with 2.38 Hz without Visual Memory.}

\section{Evaluation Protocol and Random Seeds}
\label{app:evaluation_protocol}


\red{To ensure reliable and reproducible evaluation, we follow the evaluation protocols of RMBench and RoboTwin-MeM, evaluating each task across 100 distinct seeds. These seeds correspond to different simulation environment initializations, reducing dependence on any single evaluation configuration. The success rate for each task is computed as the proportion of successful episodes among the 100 evaluation trials. All methods are evaluated under the same benchmark-specific protocol to ensure consistent comparisons.}

\section{Additional Experimental Details and Analyses}
\label{app:additional_experiments}

\subsection{Memory Representation Ablation}
\label{app:memory_representation_details}


\red{To evaluate the contributions of different memory modalities, we separately remove Language Memory and Visual Memory and adjust the inputs to the Planner and VLA accordingly. In the w/o LM variant, historical language records and source indices are removed, leaving the Planner to rely on the current observation and task instruction, while the Executor receives all available visual memories. In the w/o VM variant, historical visual memory is removed. For both variants, the Planner and VLA are retrained under the corresponding configurations and evaluated using the same protocol as the full \method{}.}

\subsection{Memory Granularity Ablation}
\label{app:memory_granularity_details}


\red{To investigate the contributions of different visual memory granularities, we separately remove scene-level and object-level visual memory and adjust the inputs to the Planner and VLA accordingly. Apart from the removal of the corresponding memory components, the remaining model architecture, training procedure, and evaluation settings are kept consistent with the full \method{}. All variants are retrained and evaluated under the same experimental protocol.}

\subsection{Completion Classifier Ablation}
\label{app:completion_details}

\red{For Oracle Completion, ground-truth completion signals are derived from simulator physical states using task-specific completion criteria. Specifically, Press Button checks whether the target button has been successfully pressed; Rearrange Blocks considers button activation, block positions, and gripper states; and Cover Blocks evaluates the spatial relationships between covers and their corresponding blocks. The settings of Subtask-specific Median and Global Average are described in the main text. For a fair comparison, all variants use the same Planner and VLA, differing only in the mechanism used to trigger memory updates.
}
\subsection{Historical Memory Retrieval Settings}
\label{app:retrieval_details}


\red{
\textbf{Oracle Source.}
For the Oracle Source variant, we replace Planner-predicted historical source indices with ground-truth indices. In addition, ground-truth bounding boxes and corresponding object crops are used for key objects in the relevant video frames, instead of relying on Planner-predicted object localization. The remaining memory processing and downstream execution procedures are kept unchanged. This setting evaluates the combined impact of errors in historical source selection and visual evidence localization on downstream task performance.
}


\red{
\textbf{Retrieval Strategies.}
For Recent-$k$ and Random-$k$, we adopt task-specific retrieval sizes. Specifically, we set $k=2$ for Swap T, which consists of three subtasks, and $k=3$ for Pick Objects in Order, which involves a larger number of subtasks. Recent-$k$ retrieves the most recent $k$ historical memory entries, while Random-$k$ randomly selects $k$ entries from the available history. These settings allow us to evaluate different retrieval strategies without simply providing all historical memories.
}

\red{
\textbf{All History.}
For the All History variant, we disable selective historical source retrieval and provide the Executor with all available visual memories from completed subtasks. These memories include both Task Memory and Object Memory. Task Memory is maintained for every completed subtask, while Object Memory selectively preserves visual evidence of key objects based on the Planner's predictions.
}
\red{
\textbf{Training Protocol.}
For all ablation variants, the corresponding VLA and Planner are retrained under their respective retrieval settings, rather than directly modifying the retrieval strategy of the original \method{} at inference time.
}

\section{Overall execution procedure of \method{}}
\label{app:exec}

The overall execution procedure of \method{} is summarized in Algorithm~\ref{alg:overall}. At each subtask boundary, the Planner predicts the current subtask description, relevant historical memory indices, and task-relevant object regions. The corresponding visual memory are then retrieved from the Memory Bank and incorporated into the low-level Executor. Once the Completion Classifier confirms that the current subtask is completed, the language and visual memory are updated, and the system proceeds to the next subtask.

\begin{algorithm}[htbp]
\caption{OnCue}
\label{alg:overall}
\small
\begin{algorithmic}[1]

\Require Global goal $g$, initial observation $I_0$,
Planner $\mathcal{P}$, Executor $\pi_\theta$,
Completion Classifier $\mathcal{C}_\phi$,
completion threshold $\delta$ 

\State Initialize language memory $\mathcal{L} \gets \emptyset$
\State Initialize Memory Bank $\mathcal{M} \gets \emptyset$
\State Initialize subtask index $k \gets 1$ and current observation $I \gets I_0$

\While{the global task is not completed}

    \State $I_k^{\mathrm{start}} \gets I$
    
    \Comment{Plan: predict current task, retrieval addresses, and future memory}
    \State $(d_k,\mathcal{R}_k,\mathcal{B}_k)
    \gets
    \mathcal{P}(I_k^{\mathrm{start}}, g, \mathcal{L})$
    \State $\mathcal{R}_k
    \gets
    \mathcal{R}_k \cap \{1,\ldots,k-1\}$
    
    \Comment{Construct candidate object memory from the current stage}
    \State $\widetilde{\mathcal{O}}_k \gets \emptyset$
    \ForAll{$b_{kj} \in \mathcal{B}_k$}
        \State $\hat{b}_{kj}
        \gets
        \mathrm{SAM3}(I_k^{\mathrm{start}}, b_{kj})$
        \State $y_{kj}
        \gets
        \mathrm{Crop}(I_k^{\mathrm{start}}, \hat{b}_{kj})$
        \State $\widetilde{\mathcal{O}}_k
        \gets
        \widetilde{\mathcal{O}}_k
        \cup
        \{(\hat{b}_{kj},y_{kj})\}$
    \EndFor
    
    \Comment{Retrieve and encode historical visual memory on demand}
    \State $\mathcal{V}_k \gets \emptyset$
    \ForAll{$i \in \mathcal{R}_k$}
        \State $(I_i^{\mathrm{start}},\mathcal{O}_i)
        \gets
        \mathcal{M}[i]$
        \State Retrieve $d_i$ from language memory $\mathcal{L}$
        
        \State $x_i^{\mathrm{task}}
        \gets
        \mathrm{VLMEnc}(I_i^{\mathrm{start}}, d_i)$
        
        \State $\mathcal{Z}_i \gets \emptyset$
        \ForAll{$(\hat{b}_{ij},y_{ij}) \in \mathcal{O}_i$}
            \State $v_{ij} \gets \mathrm{DINOv3}(y_{ij})$
            \State $s_{ij} \gets \mathrm{Fourier}(\hat{b}_{ij})$
            \State $z_{ij} \gets \mathrm{Fuse}(v_{ij},s_{ij})$
            \State $\mathcal{Z}_i
            \gets
            \mathcal{Z}_i \cup \{z_{ij}\}$
        \EndFor
        
        \State $\mathcal{V}_k
        \gets
        \mathcal{V}_k
        \cup
        \{x_i^{\mathrm{task}},\mathcal{Z}_i\}$
    \EndFor
    
    \Comment{Execute the current subtask}
    \State Let $b$ denote the starting control step of subtask $k$
    \State $c \gets 0$
    
    \While{$c < 2$}
    
        \State $\mathbf{a}_t
        \gets
        \pi_\theta
        (I_t,\xi_{b:t},d_k,\mathcal{V}_k)$
        \Comment{memory branch is skipped if $\mathcal{R}_k=\emptyset$}
        
        \State Execute $\mathbf{a}_t$ and update $I_t$ and robot state $\xi_t$
        
        \State $p_t^{\mathrm{end}}
        \gets
        \mathcal{C}_\phi(I_{b:t},d_k,\xi_{b:t})$
        
        \If{$p_t^{\mathrm{end}} \geq \delta$}
            \State $c \gets c+1$
        \Else
            \State $c \gets 0$
        \EndIf
        
    \EndWhile
    
    \Comment{Update language and visual memory after confirmed completion}
    \State $\mathcal{L}
    \gets
    \mathrm{Append}(\mathcal{L},(k,d_k))$
    \State $\mathcal{M}[k]
    \gets
    (I_k^{\mathrm{start}},\widetilde{\mathcal{O}}_k)$
    
    \State $k \gets k+1$
    \State $I \gets$ current observation

\EndWhile

\end{algorithmic}
\end{algorithm}

\end{document}